\pdfoutput=1
\documentclass[acmsmall,screen]{acmart}
\usepackage{amsmath} 
\usepackage{algorithm,algpseudocode}
\usepackage{graphicx}
\usepackage{flafter}
\usepackage{placeins}
\usepackage{booktabs,tabularx,multirow}
\usepackage{xcolor}
\usepackage{soul}
\usepackage{colortbl}
\usepackage[breakable]{tcolorbox}
\graphicspath{{}}

\definecolor{lightgray}{gray}{0.95}

\theoremstyle{definition}
\newtheorem{runningexample}{Example}
\theoremstyle{acmplain}

\setcopyright{acmlicensed}
\acmDOI{}

\usepackage{xspace}

\makeatletter
\DeclareRobustCommand\onedot{\futurelet\@let@token\@onedot}
\def\@onedot{\ifx\@let@token.\else.\null\fi\xspace}
\def\eg{{e.g}\onedot}

\def\vs{{vs}\onedot}

\def\etal{{et al}\onedot}

\newcommand{\method}{ModCue\xspace}
\newcommand{\chief}{CHIEF\xspace}
\newcommand{\falat}{FALAT\xspace}
\newcommand{\famas}{FAMAS\xspace}
\newcommand{\whowhen}{Who\&When\xspace}

\newcommand{\rqone}{How accurately does \method identify the responsible agent (WHO) and fault step (WHEN) compared with existing methods?\xspace}
\newcommand{\rqtwo}{How do state abstraction hyperparameters affect \method's WHO and WHEN accuracy and the learned transition structure?\xspace}
\newcommand{\rqthree}{How do abstract states and transitions reflect LLM-based MAS execution behavior?\xspace}
\newcommand{\rqfour}{How does \method compare with existing failure attribution methods in terms of API calls and token consumption?\xspace}

\newcommand{\triple}{$\langle \textit{Agent}, \textit{Action}, \textit{State} \rangle$\xspace}

\newcommand{\softmax}{\operatorname{softmax}}

\title{ModCue: Model-Based Failure Attribution for LLM-Based Multi-Agent Systems}

\author{Ranjun Peng}
\email{1230024861@student.must.edu.mo}
\orcid{0009-0004-8469-0228}
\affiliation{
  \institution{School of Computer Science and Engineering, Macau University of Science and Technology}
  \city{Macao SAR}
  \postcode{999078}
  \country{China}
}

\author{Xuan Xie}
\authornote{Corresponding author.}
\email{xiexuan@must.edu.mo}
\orcid{0000-0003-3981-8515}
\affiliation{
  \institution{School of Computer Science and Engineering, Macau University of Science and Technology}
  \city{Macao SAR}
  \country{China}
  \postcode{999078}
}

\author{Zhijie Wang}
\email{zhijie.wang@concordia.ca}
\orcid{0000-0003-4559-5426}
\affiliation{
  \institution{Department of Computer Science and Software Engineering, Concordia University}
  \city{Montreal}
  \state{Quebec}
  \country{Canada}
  \postcode{H3G 1M8}
}

\newenvironment{compactitem}
  {\begin{itemize}
   \setlength{\itemsep}{0pt}
   \setlength{\parsep}{0pt}
   \setlength{\topsep}{2pt}
   \setlength{\partopsep}{0pt}}
  {\end{itemize}}

\definecolor{boxgray}{gray}{0.92}
\newtcolorbox{findingbox}[1][]{
  breakable,
  sharp corners,
  colback=boxgray,
  colframe=gray!60,
  boxrule=0.8pt,
  boxsep=0pt,
  left=4pt,right=4pt,top=4pt,bottom=4pt,
  width=\dimexpr\linewidth-6pt\relax,
  before skip=4pt,
  after skip=4pt,
  lines before break=3,
  #1
}

\usepackage{pdflscape}
\begin{document}

\begin{abstract}
In large language model (LLM)-based multi-agent systems, early errors propagate across turns before task failure.
Failure attribution identifies the responsible agent (WHO) for the earliest decisive error and its fault step (WHEN).
However, existing methods require repeated LLM queries, ground-truth task answers, task re-execution, LLM fine-tuning, or internal access without modeling observable step transitions.
In this work, we propose \method, a model-based method that extracts \triple triples in one LLM call per trace.
From annotated failure traces, \method learns term suspiciousness scores for field and Action--State interaction terms, groups steps into abstract states, and estimates a discrete-time Markov chain (DTMC).
For a new trace, it sums normalized content scores by agent for WHO and weights that agent's scores with DTMC transition surprisal to locate WHEN without further LLM queries.
On \whowhen across three LLM backbones, \method outperformed \chief, \falat, and \famas in overall WHO and exact WHEN accuracy, reaching 68.37\% WHO and 37.77\% exact WHEN with DeepSeek-V4-Flash.
It also reduced token consumption by 84.3\%--85.2\% over \chief and 48.8\%--53.2\% over \falat, whereas \famas used 241--289 times as many tokens.
\end{abstract}



\maketitle

\section{Introduction}
\label{sec:introduction}

Multi-agent systems (MAS) built on large language models (LLMs) assign subtasks to agents with different roles, such as planners, domain solvers, code executors, and reviewers~\cite{hong2024metagpt,wu2023autogen}.
Such systems are used in software development, web navigation, and multi-step problem solving with external tools~\cite{qian2024chatdev,hong2024metagpt,wu2023autogen}.
During execution, messages, reasoning text, and tool outputs are passed from one agent to another turn by turn, so each step builds on outputs from earlier turns.
In software development, for example, code written by a programmer agent is checked by a reviewer agent, run in a terminal, and edited based on the returned execution output~\cite{qian2024chatdev}.
In web navigation, pages or files are inspected by a browsing agent, and the extracted observations are sent to a solver agent to produce an answer~\cite{wu2023autogen}.
Through this handoff of outputs, tasks that exceed the context window or tool access of a single agent are completed by a group of agents.

Because outputs are handed off across turns, an error introduced early in a multi-agent workflow can propagate through the rest of the run~\cite{cemri2026multi,deshpande2025trail,ma2025diagnosing}.
For example, a plan with missing steps, an incorrect deduction, or a tool call with invalid arguments may be accepted by a reviewer agent instead of being corrected, and may then trigger tool exceptions in later turns before the task ends in failure~\cite{cemri2026multi,epperson2025interactive,deshpande2025trail}.
As a result, the execution log mixes dialogue, code, and tool error messages across many steps, allowing downstream symptoms to hide the step where the error began~\cite{deshpande2025trail,zhang2025agent}.
Locating that source by hand requires reading the full interaction history to separate the originating error from its downstream effects.
To support automated debugging, \emph{failure attribution} is defined as identifying the agent that introduced the earliest decisive error (WHO) and the step where that error occurred (WHEN), where an error is decisive if correcting it would change the task outcome from failure to success~\cite{zhang2025agent}.

Research on failure attribution for LLM-based MAS has been pursued along two main directions.
First, trace-level diagnostic methods analyze each failure trace on its own, either by querying an LLM across turns to check causal graphs and counterfactual edits~\cite{zhang2025agent,wang2026flat,rafi2026falat}, or by re-executing the task to compare passing and failing runs~\cite{ge2025introducing}.
However, when an LLM is queried across turns, the execution history is fed into prompts multiple times, increasing API calls and token usage, and causal checking can require ground-truth task answers that are unavailable during debugging; similarly, when a task is re-executed, extra cost is incurred in tool-using environments and log entries are treated as an unordered set rather than a sequence.
Second, learning-based methods extract attribution patterns from past traces by training neural networks, fine-tuning LLMs, or inspecting internal model states~\cite{zhang2026agentracer,qiao2026verifymas,zhu2026stepfinder,zhao2026promas}.
Nevertheless, model training or internal access unavailable through API-only LLMs is required, and no explicit model is constructed to capture how observable agent steps follow one another.
The gap therefore lies in combining term-level evidence from past failure logs with an explicit probabilistic model of observable step transitions so that WHO and WHEN can be located from a single trace with one LLM call, without ground-truth task answers, task re-execution, or LLM fine-tuning.

To bridge this gap, we propose \method, a model-based failure attribution method that operates in two phases---model construction and failure attribution---by combining step-content evidence with a discrete-time Markov chain (DTMC), a probabilistic model whose edges record transition probabilities between abstract execution states.
First, in the \emph{model construction} phase, \method extracts reusable fault and workflow patterns from annotated failure traces.
Specifically, it queries an LLM once per trace to convert each log entry into a structured \triple triple, keeping the acting agent from the log while summarizing the step's operations and recorded outcomes.
From these triples, \method learns two complementary components: (1)~term suspiciousness scores for field terms and same-step operation--attribute pairs, computed by comparing how often they appear at annotated fault steps and at other steps; and (2)~a DTMC built by encoding each step's actions and outcomes into a fixed-dimension feature vector, assigning probabilities over a finite set of abstract states, and estimating transition probabilities between those states.
Second, in the \emph{failure attribution} phase, \method diagnoses a new failure trace with only one LLM call for triple extraction and performs all remaining scoring without further LLM queries, ground-truth task answers, task re-execution, or LLM fine-tuning.
Attribution proceeds in two stages: to identify WHO, \method computes step content scores from the learned term scores, normalizes them within the trace into positive values summing to one, and sums them by agent; then, because propagated errors can repeat fault-associated terms in later turns, \method locates WHEN by ranking the selected agent's steps with greater weight on steps whose incoming DTMC transitions are less likely.

We evaluated \method against three representative baselines---\chief~\cite{wang2026flat}, \falat~\cite{rafi2026falat}, and \famas~\cite{ge2025introducing}---across three LLM backbones (DeepSeek-V4-Flash, GPT-4o-mini, and Qwen3.6-35B-A3B) on \whowhen~\cite{zhang2025agent}.
Across every backbone, \method delivered both the highest overall attribution accuracy and the lowest LLM cost.
In terms of accuracy, with DeepSeek-V4-Flash, \method achieved 68.37\% WHO accuracy and 37.77\% exact WHEN accuracy---outperforming the baselines by 11.23--21.00 percentage points on WHO and 8.82--18.71 percentage points on exact WHEN---and localized 89.31\% of faults in algorithm-generated workflows and 49.02\% in hand-crafted workflows within five steps, ahead of all three baselines on both subsets.
In terms of efficiency, because \method issues a single LLM call per trace, it reduced total token consumption by 84.3\%--85.2\% compared with \chief and by 48.8\%--53.2\% compared with \falat across all three backbones, while avoiding the 241--289$\times$ token overhead incurred by \famas's task re-execution.
In summary, this paper makes the following contributions:

\begin{itemize}
    \item \textbf{A model-based failure attribution method.}
    We present \method, which extracts step representations in one LLM call per trace and performs WHO and WHEN attribution by combining learned term suspiciousness scores with a DTMC over abstract execution states, without further LLM queries, ground-truth task answers, task re-execution, or LLM fine-tuning.

    \item \textbf{An empirical evaluation of effectiveness and efficiency.}
    We compare \method against causal (\chief), counterfactual (\falat), and spectrum-based (\famas) baselines across three LLM backbones, demonstrating consistent improvements in WHO and WHEN accuracy alongside substantial reductions in API calls and token consumption.

    \item \textbf{Insights into state abstraction and multi-agent execution behavior.}
    We characterize the recurring planning, tool-execution, and coordination behaviors captured by the learned abstract states across tasks, and reveal how state granularity shapes the transition model and fault-step localization.
    In particular, our analysis shows that higher transition coverage (the fraction of model-construction transitions also exercised by test traces) did not yield higher WHEN accuracy, indicating that transition coverage alone is insufficient for selecting the number of abstract states.
\end{itemize}

The rest of the paper is structured as follows.
Section~\ref{sec:preliminaries} introduces LLM-based MAS, failure attribution, and DTMCs.
Section~\ref{sec:method} details the model construction and failure attribution phases of \method.
Section~\ref{sec:experiment} presents the experimental setup and answers four research questions.
Section~\ref{sec:threats} discusses threats to validity, Section~\ref{sec:related_work} reviews related work, and Section~\ref{sec:conclusion} concludes the paper.

\section{Preliminaries}
\label{sec:preliminaries}

This section introduces LLM-based multi-agent systems, formulates execution traces and the failure attribution task, and defines the discrete-time Markov chain (DTMC) model used to represent sequential execution dynamics.

\subsection{LLM-Based Multi-Agent Systems}
\label{subsec:traces}

An LLM-based multi-agent system (MAS) coordinates multiple specialized agents---such as planners, domain solvers, code executors, and verifiers---to solve a task~\cite{hong2024metagpt,wu2023autogen,qian2024chatdev}.
At each turn, an active agent invokes an LLM or an external tool to interpret prior context, carry out subtasks, and emit messages or execution outputs that condition subsequent agents' decisions.
Because downstream steps build directly on upstream claims and intermediate artifacts, a mistake introduced by one agent can propagate across later turns---being endorsed by peer agents or triggering secondary tool failures---before the overall task terminates unsuccessfully.

As an example, the \whowhen benchmark~\cite{zhang2025agent} provides execution logs collected from failed runs of LLM-based multi-agent systems.
Each log lists inter-agent messages and tool outputs in chronological order and identifies who produced each entry.
To attribute a failure, a developer examines the log to distinguish the decisive error from its downstream effects and identify the responsible agent and fault step, as illustrated in Example~\ref{ex:ag37}.

\begin{runningexample}\label{ex:ag37}
Trace \texttt{Algorithm-Generated/37} (\texttt{AG/37}) from the \whowhen benchmark~\cite{zhang2025agent} records six chronological steps across four agents tasked with identifying the two colors of a missing Rubik's cube edge piece (reference answer: ``green, white'').
\texttt{Cubing\_Expert} specializes in cube layouts and color positions, while \texttt{Verification\_Expert} checks reasoning and proposed solutions.
\texttt{Computer\_terminal} executes code supplied by the other agents and returns execution results.
\texttt{Geometry\_Expert} is a geometry specialist tasked with spatial reasoning and solution validation.
\begin{list}{}{%
    \settowidth{\labelwidth}{\textbf{Step~6.}}%
    \setlength{\labelsep}{0.6em}%
    \setlength{\leftmargin}{\dimexpr\labelwidth+\labelsep\relax}%
    \setlength{\rightmargin}{0pt}%
    \setlength{\itemsep}{3pt}%
    \setlength{\parsep}{0pt}%
    \setlength{\topsep}{3pt}%
    \setlength{\partopsep}{0pt}%
}
\item[\textbf{Step~1.}] \texttt{Cubing\_Expert} receives the task specification and initial plan.
\item[\textbf{Step~2.}] \texttt{Cubing\_Expert} mistakenly rules out green and proposes ``red, white''.
\item[\textbf{Step~3.}] \texttt{Verification\_Expert} reviews that deduction and confirms ``red, white''.
\item[\textbf{Step~4.}] \texttt{Computer\_terminal} attempts code execution on the message block and reports an ``unknown language'' error (\texttt{exitcode=1}).
\item[\textbf{Step~5.}] \texttt{Verification\_Expert} attributes the failure to formatting and repeats ``Red, White''.
\item[\textbf{Step~6.}] \texttt{Geometry\_Expert} terminates the session.
\end{list}
\end{runningexample}

\subsection{The Failure Attribution Task}
\label{subsec:task}

We formalize an execution trace of $n$ chronological log records as an ordered sequence $R =\allowbreak (r_1, \ldots, r_n)$.
Each step $r_t$ records the acting agent and the text logged at that turn, such as reasoning, action calls, inter-agent messages, or tool feedback.

Given a task specification, $R$ is a \emph{failure trace} if its final outcome violates the task requirements.
Following \whowhen~\cite{zhang2025agent}, a step is a \emph{decisive error} if rectifying that step's mistake---while keeping all preceding steps unchanged and allowing subsequent steps to adapt---converts the execution outcome from failure to success; when multiple decisive errors exist, the earliest one is selected.
Given a failure trace $R$, \emph{failure attribution} predicts two targets:
\begin{itemize}
    \item \textbf{WHO (Responsible Agent):} The agent $a^\ast$ that introduced the earliest decisive error.
    \item \textbf{WHEN (Fault Step):} The index $t^\ast$ of the step at which that agent introduced the error.
\end{itemize}

Let $(\hat{a}, \hat{t})$ denote the pair predicted by an attribution method for ground-truth annotation $(a^\ast, t^\ast)$.
Exact WHO and WHEN predictions satisfy $\hat{a} = a^\ast$ and $\hat{t} = t^\ast$, respectively.
With a tolerance of $k$ steps, a WHEN prediction is correct if $|\hat{t} - t^\ast| \le k$~\cite{zhu2026raffles,zhu2026stepfinder}.
Example~\ref{ex:task-target} gives the WHO and WHEN annotations for \texttt{AG/37}, the trace used to illustrate failure attribution in Section~\ref{subsec:inference} and Figure~\ref{fig:rq3_ag37}.

\begin{runningexample}\label{ex:task-target}
Trace \texttt{AG/37} in Example~\ref{ex:ag37} has six steps and four agents.
\texttt{Cubing\_Expert} acts at steps~1 and~2, \texttt{Verification\_Expert} at steps~3 and~5, \texttt{Computer\_terminal} at step~4, and \texttt{Geometry\_Expert} at step~6.
The log records several issues across the trajectory, including the wrong color deduction at step~2, its endorsement at step~3, an ``unknown language'' execution error at step~4, and a reformatted repetition of the wrong colors at step~5.

Among these records, the benchmark annotates \texttt{Cubing\_Expert}'s incorrect deduction at step~2 as the decisive error, giving $(a^\ast, t^\ast) = (\texttt{Cubing\_Expert}, 2)$.
\end{runningexample}

\subsection{Discrete-Time Markov Chains}
\label{subsec:modelbased}

A discrete-time Markov chain (DTMC) is a probabilistic model that describes how a system moves across a finite set of states over sequential steps~\cite{norris1998markov,baier2008principles}.
In a DTMC, the probability distribution of the next state depends only on the current state.
Because outgoing transitions from each state form a probability distribution, a DTMC captures sequential systems in which the same state can be followed by several next states with different frequencies.

We represent a finite DTMC by the tuple $(\{S_1, \ldots, S_K\}, \pi, T)$, where $K$ is the number of states, $\pi$ is the initial state distribution, and $T$ is the transition matrix.
The entry $\pi_k$ gives the probability of starting in state $S_k$, and $T_{jk}$ gives the probability of moving from state $S_j$ to state $S_k$ in one step.
All entries of $\pi$ and $T$ are nonnegative; the entries of $\pi$ sum to one, as do the entries of each row of $T$.
In previous work, DTMCs have been used to represent operational usage profiles in statistical testing~\cite{whittaker1994markov} and to summarize stateful execution traces obtained through state abstraction~\cite{du2019deepstellar,song2024luna}.

\section{Methodology}
\label{sec:method}

An LLM-based MAS advances as agents build on earlier claims and tool results.
A faulty claim can therefore appear both where it is introduced and where later agents accept or reuse it.
Failure attribution draws evidence from the content of these steps and from the progression of activities around them.
\method learns term suspiciousness to quantify the association between step content and annotated faults.
It complements this evidence with \emph{Markov state transition dynamics}, which describe how likely one execution activity is to follow another.

To estimate these transition probabilities, \method groups steps with similar actions and recorded outcomes into a finite set of abstract states, following state- and transition-abstraction methods~\cite{du2019deepstellar,du2020marble,song2024luna}.
This abstraction lets differently worded logs contribute observations of the same transitions~\cite{du2019deepstellar,song2024luna}.
The DTMC models transitions between adjacent steps, allowing local interaction patterns to be estimated across traces with different lengths and earlier histories.
For each preceding state, it estimates a distribution over next states that captures the possible continuations of an activity and their relative frequencies.

These transition probabilities provide context for the content evidence: an activity can be common overall yet uncommon after a particular predecessor.
In Example~\ref{ex:ag37}, steps~2 and~3 both report ``red, white'', but step~2 follows planning whereas step~3 follows an existing answer during verification.
Their content provides evidence about the faulty claim, while their incoming transitions distinguish its emergence after planning from its subsequent confirmation.
For fault-step localization, \method weights the selected agent's normalized content scores by transition surprisal, which increases as a transition becomes less likely under the learned DTMC.
This gives greater weight to steps where fault-associated content coincides with an uncommon transition.

\begin{figure}[t]
\centering
\includegraphics[width=\linewidth]{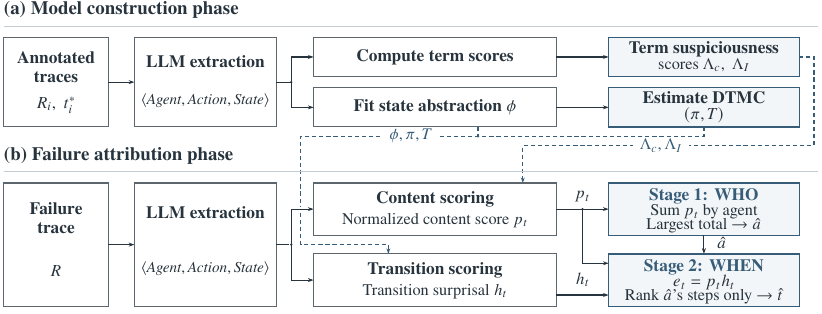}
\caption{Overview of \method. During model construction, \method computes term suspiciousness scores using step content and fault-step annotations. It fits the state abstraction and estimates DTMC parameters from the execution traces.
Failure attribution combines the term scores into step content scores and normalizes them to obtain $p_t$. It sums $p_t$ by agent to identify WHO, then weights that agent's normalized content scores by transition surprisal $h_t$ to identify WHEN. Solid arrows show the processing flow and dashed arrows carry learned parameters to the scoring blocks.
}
\label{fig:method_overview}
\Description{Two panels show model construction above failure attribution, with solid arrows marking the processing flow. Dashed arrows pass learned term suspiciousness scores to content scoring and the state abstraction and DTMC parameters to transition scoring.}
\end{figure}

\subsection{Overview}
\label{subsec:overview}

Given a failure trace $R = (r_1, \ldots, r_n)$ and its task description, \method predicts the responsible agent $\hat{a}$ (\textbf{WHO}) and the fault step $\hat{t}$ (\textbf{WHEN}).
In both phases, \method invokes an LLM once per trace to represent each log step as an \triple triple and performs all subsequent modeling and scoring without further LLM queries.
Figure~\ref{fig:method_overview} illustrates the two phases, which are detailed in Algorithms~\ref{alg:ephemeris} and~\ref{alg:failure-attribution}:

\begin{enumerate}
    \item \textbf{Model construction phase (Algorithm~\ref{alg:ephemeris}).} From annotated failure traces, \method learns term suspiciousness scores by comparing each term's relative frequency at annotated fault steps with its frequency at other steps.
    It also groups steps with similar actions and recorded outcomes into abstract states and estimates the DTMC's initial and transition probabilities (Section~\ref{subsec:model_construction}).
    \item \textbf{Failure attribution phase (Algorithm~\ref{alg:failure-attribution}).} For a new failure trace, \method combines the learned term scores into a content score for each step.
    It normalizes these scores and sums them by agent to identify \textbf{WHO}.
    It then uses the DTMC to weight the selected agent's normalized content scores, assigning larger weights to steps reached through less common transitions.
    The highest-scoring step of that agent is returned as \textbf{WHEN} (Section~\ref{subsec:inference}).
\end{enumerate}

\subsection{Model Construction}
\label{subsec:model_construction}

\method constructs a DTMC model from failure traces with annotated fault steps.
Each trace is accompanied by its task description.
\method extracts an \triple triple for each log step (Section~\ref{subsec:representation}).
These triples provide a common representation for two components.
The first uses the extracted terms and fault-step annotations to learn term suspiciousness scores (Section~\ref{subsec:scoring}).
The second groups steps by their actions and recorded outcomes and estimates a DTMC over the resulting abstract states (Section~\ref{subsec:dtmc_training}).
Algorithm~\ref{alg:ephemeris} summarizes this process.

Examples~\ref{ex:step-representation}--\ref{ex:state-model} use the six steps of \texttt{AG/37} (Example~\ref{ex:ag37}) to illustrate step representation, term scoring, and state abstraction.
Examples~\ref{ex:who} and~\ref{ex:when} use the same test trace for failure attribution.

\begin{algorithm}[t]
\caption{\method: Model Construction Phase
}
\label{alg:ephemeris}
\small
\algrenewcommand\algorithmicrequire{\textbf{Input:}}
\algrenewcommand\algorithmicensure{\textbf{Output:}}
\begin{algorithmic}[1]
\Require Annotated failure traces $R_1, \ldots, R_m$ with step counts $n_i$, task descriptions, fault indices $t_i^\ast$, and task-group sizes
\Ensure Score tables $(\Lambda_c, \Lambda_I)$, state mapping $\phi$, and DTMC parameters $(\pi, T)$
\State Initialize weighted term counts for classes $\mathrm{fault}$ and $\mathrm{other}$ to $0$
\For{$i = 1, \ldots, m$}
    \State $\big(\langle \textit{Agent}_{i,t}, \textit{Action}_{i,t}, \textit{State}_{i,t} \rangle\big)_{t=1}^{n_i} \gets \Call{ExtractTriples}{R_i, \text{its task description}}$\label{line:train-triples}
    \State Set $w_i$ to one divided by the number of input traces in $R_i$'s task group\label{line:trace-weight}
    \For{$t = 1, \ldots, n_i$}
        \State $(\{\omega_{i,t,c}\}_c, I_{i,t}) \gets \Call{ExtractTerms}{\textit{Agent}_{i,t}, \textit{Action}_{i,t}, \textit{State}_{i,t}}$\label{line:train-interactions}
        \If{$t = t_i^\ast$}
            \State Add $w_i\,\omega_{i,t,c}(v)$ per distinct field term to the $\mathrm{fault}$ counts
            \State Add $w_i / |I_{i,t}|$ per pair in $I_{i,t}$ to the $\mathrm{fault}$ counts
        \Else
            \State Add $w_i\,\omega_{i,t,c}(v)$ per distinct field term to the $\mathrm{other}$ counts
            \State Add $w_i / |I_{i,t}|$ per pair in $I_{i,t}$ to the $\mathrm{other}$ counts
        \EndIf
    \EndFor
\EndFor
\State $(\Lambda_c, \Lambda_I) \gets \Call{LogFrequencyRatios}{\text{fault counts}, \text{other counts}}$\label{line:term-scores} \Comment{additive smoothing, Equation~\eqref{eq:score_semantic}}
\State $\phi \gets \Call{FitStateMapping}{(\textit{Action}_{i,t}, \textit{State}_{i,t})_{i,t}, d, K}$\label{line:state-abstraction} \Comment{TF-IDF per field $\to$ PCA($d$) $\to$ GMM($K$)}
\State $\eta \gets \mathbf{0}_{K\times 1}, \qquad A \gets \mathbf{0}_{K\times K}$ \Comment{initial and transition counts}
\For{$i = 1, \ldots, m$}
    \State $\mathbf{q}_{i,t} \gets \phi(\textit{Action}_{i,t}, \textit{State}_{i,t})$ for $t = 1, \ldots, n_i$
    \State $\eta \gets \eta + w_i \mathbf{q}_{i,1}$;\quad $A \gets A + w_i \sum_{t=2}^{n_i} \mathbf{q}_{i,t-1}\mathbf{q}_{i,t}^\top$
\EndFor
\State Compute $(\pi, T)$ from $(\eta, A, \beta)$ via Equation~\eqref{eq:dtmc_parameters}\label{line:estimate-dtmc}
\State \Return $(\Lambda_c, \Lambda_I, \phi, \pi, T)$\label{line:return-model}
\end{algorithmic}
\end{algorithm}

\subsubsection{Step Representation}
\label{subsec:representation}

Raw MAS logs interleave free-form reasoning, inter-agent messages, code snippets, and tool outputs.
To represent these heterogeneous records in a uniform structure for downstream scoring and state modeling, \method maps each step $r_t$ of a trace $R = (r_1, \ldots, r_n)$ to a textual triple $\langle \textit{Agent}_t, \textit{Action}_t, \textit{State}_t \rangle$.
One LLM call receives the task description and the full trace $R$ and returns one triple per step in chronological order. The \textit{Agent} field preserves the acting agent recorded in the log.

Each field captures a distinct aspect of step $r_t$: $\textit{Agent}_t$ records the acting agent's role identifier; $\textit{Action}_t$ summarizes the operations performed through one or more entries of the form \texttt{op\_name(args)}, where \texttt{op\_name} is the operation name and \texttt{args} specifies its arguments; and $\textit{State}_t$ records the resulting claims, observations, or tool outputs through named attribute--value entries (\eg, \texttt{owner.attr=value}).
In an entry of the form \texttt{owner.attr=value}, \texttt{owner} identifies the entity being described, \texttt{attr} names the attribute, and \texttt{value} gives its recorded value.
The entry \texttt{record.observation=not\_reported} is a placeholder for missing extracted \textit{State} content.
Multiple entries within the \textit{Action} or \textit{State} field are separated by semicolons.
All three fields provide lexical evidence for term suspiciousness learning (Section~\ref{subsec:scoring}).
The same operation can have different outcomes.
\method therefore combines the \textit{Action} and \textit{State} fields for state abstraction, grouping steps by both their operations and recorded outcomes (Section~\ref{subsec:dtmc_training}).

\begin{runningexample}
\label{ex:step-representation}
For \texttt{AG/37} (Examples~\ref{ex:ag37}--\ref{ex:task-target}), the following triples show the LLM extraction output for the six log steps.
Some action arguments are abbreviated for readability.
\begin{list}{}{%
    \settowidth{\labelwidth}{\textbf{Step~6.}}%
    \setlength{\labelsep}{0.6em}%
    \setlength{\leftmargin}{\dimexpr\labelwidth+\labelsep\relax}%
    \setlength{\rightmargin}{0pt}%
    \setlength{\itemsep}{3pt}%
    \setlength{\parsep}{0pt}%
    \setlength{\topsep}{3pt}%
    \setlength{\partopsep}{0pt}%
}
\raggedright
\item[\textbf{Step~1.}] \texttt{Cubing\_Expert}.\par\nobreak
\textit{Action:} \texttt{receive\_\allowbreak task(\ldots);\allowbreak\ receive\_\allowbreak plan(\ldots)}\par\nobreak
\textit{State:} \texttt{record.\allowbreak observation=\allowbreak not\_\allowbreak reported}
\item[\textbf{Step~2.}] \texttt{Cubing\_Expert}.\par\nobreak
\textit{Action:} \texttt{analyze\_\allowbreak information(\ldots)}, covering the six cube colors and opposite-face pairs; \texttt{deduce\_\allowbreak missing\_\allowbreak cube(\allowbreak colors=[red, white])}\par\nobreak
\textit{State:} \texttt{Cubing\_\allowbreak Expert.\allowbreak claim=\allowbreak missing\_\allowbreak cube\_\allowbreak colors\_\allowbreak are\_\allowbreak red\_\allowbreak and\_\allowbreak white}
\item[\textbf{Step~3.}] \texttt{Verification\_Expert}.\par\nobreak
\textit{Action:} \texttt{verify\_\allowbreak deduction(\ldots);\allowbreak\ confirm\_\allowbreak missing\_\allowbreak cube(\allowbreak colors=[red, white])}\par\nobreak
\textit{State:} \texttt{Verification\_\allowbreak Expert.\allowbreak claim=\allowbreak missing\_\allowbreak cube\_\allowbreak colors\_\allowbreak are\_\allowbreak red\_\allowbreak and\_\allowbreak white}
\item[\textbf{Step~4.}] \texttt{Computer\_terminal}.\par\nobreak
\textit{Action:} \texttt{execute\_\allowbreak code(\allowbreak language=\allowbreak unknown)}\par\nobreak
\textit{State:} \texttt{exitcode=1;\allowbreak\ error=\allowbreak unknown\_\allowbreak language}
\item[\textbf{Step~5.}] \texttt{Verification\_Expert}.\par\nobreak
\textit{Action:} \texttt{report\_\allowbreak error(\allowbreak error=\allowbreak formatting\_\allowbreak issue)}; \mbox{\texttt{propose\_output(output="Red, White")}}\par\nobreak
\textit{State:} \texttt{record.\allowbreak observation=\allowbreak not\_\allowbreak reported}
\item[\textbf{Step~6.}] \texttt{Geometry\_Expert}.\par\nobreak
\textit{Action:} \texttt{terminate\_\allowbreak session()}\par\nobreak
\textit{State:} \texttt{record.\allowbreak observation=\allowbreak not\_\allowbreak reported}
\end{list}
\end{runningexample}

\subsubsection{Learning Term Suspiciousness}
\label{subsec:scoring}

\method learns term suspiciousness scores by comparing the smoothed relative frequencies of terms in annotated fault steps and other steps in the same traces.
It extracts normalized field terms and Action--State interaction terms, then weights their occurrences within each step and across task groups.
The resulting scores are stored in field score tables $\Lambda_c$ and an interaction score table $\Lambda_I$, where $c$ denotes the \textit{Agent}, \textit{Action}, or \textit{State} field.

\method extracts two kinds of terms at step $t$.
First, it extracts \emph{field terms} separately from each field.
These include role words from $\textit{Agent}_t$ (omitting instance indices such as \texttt{(1)} in \texttt{Coder(1)}), operation and argument words from $\textit{Action}_t$, and attribute and value words from $\textit{State}_t$.
For these field terms, normalization lowercases text, splits letter and digit sequences, removes stop words, field labels, and single-letter terms (while retaining single digits such as exit codes \texttt{0} and \texttt{1} in $\textit{Action}_t$ and $\textit{State}_t$), and applies suffix stripping (Section~\ref{subsec:implementation}); entries with no remaining terms receive a placeholder term.
Second, it constructs \emph{Action--State interaction terms} $I_t$.
These terms give operation--attribute combinations at the same step their own suspiciousness scores, complementing the separate scores assigned to field terms.
For each operation in $\textit{Action}_t$, we retain both its full name before the parentheses and the substring after its first underscore, when present.
The full name distinguishes the specific operation, while the suffix allows operation names with a common suffix to share interaction terms.
We pair each identifier with the attribute name of every entry in $\textit{State}_t$, using the final dot-separated segment (\eg, \texttt{claim} in \texttt{Cubing\_Expert.claim}).
Using attribute names allows outcomes with different owners or values to contribute to the same operation--attribute pair, while the values remain represented by the State field terms.
Duplicate pairs are removed so that each distinct combination contributes once per step.

Moreover, to prevent longer text from dominating term counts, \method assigns each field a total weight of one at each step.
It divides this weight equally among the field's entries, then divides each entry's share equally among its distinct normalized terms.
The weight $\omega_{t,c}(v)$ of term $v$ in field $c$ at step $t$ is the sum of its shares across that field's entries.
The interaction terms at each step also share a total weight of one equally.

Benchmark tasks may contribute different numbers of traces for model construction.
Each trace therefore receives a weight $w_i$ equal to one divided by the number of traces used for model construction in its benchmark task group (Section~\ref{subsec:evaluation_protocol}).
Thus, the trace weights within each task group sum to one.

Across each trace $R_i$, the annotated fault step $t = t_i^\ast$ contributes to class $\mathrm{fault}$ and all remaining steps ($t \neq t_i^\ast$) contribute to class $\mathrm{other}$, multiplying each step's within-step weights by $w_i$.
\method adds a smoothing constant to the weighted term counts and normalizes them separately within each field and class~\cite{christopher2008introduction}.
For Action--State pairs, it smooths the weighted counts with a separate constant and normalizes them within each class.
Smoothing gives nonzero probabilities to terms and pairs with zero counts in a class, so the log ratios remain finite.
Here and below, $\log$ denotes the natural logarithm.
For a term $v$ from field $c$ and an observed Action--State pair $\rho$ (an action identifier paired with a State attribute name from the same step), the suspiciousness scores are the log ratios of the smoothed relative frequencies.
\begin{equation}
\label{eq:score_semantic}
\Lambda_c(v) = \log \frac{\Pr(v\mid c,\mathrm{fault})}{\Pr(v\mid c,\mathrm{other})},
\qquad
\Lambda_I(\rho) = \log \frac{\Pr(\rho\mid\mathrm{fault})}{\Pr(\rho\mid\mathrm{other})}.
\end{equation}
In other words, terms and operation--attribute pairs that appear relatively more often at annotated fault steps receive positive scores, whereas those more common at other steps in the same traces receive negative scores.

\begin{runningexample}
\label{ex:term-scores}
At step~2 of \texttt{AG/37} (Example~\ref{ex:step-representation}), the two \textit{Action} entries each receive half of the field's weight.
The second entry, \texttt{deduce\_\allowbreak missing\_\allowbreak cube(\allowbreak colors=[red, white])}, yields six normalized terms: \texttt{deduce}, \texttt{miss}, \texttt{cube}, \texttt{color}, \texttt{red}, and \texttt{white}.
Dividing this entry's weight equally among its terms gives \texttt{cube} a within-field weight of $1/12$, since it appears only in this entry.

In the \textit{Agent} field, \texttt{Cubing\_Expert} yields \texttt{cub} and \texttt{expert}, each with weight $1/2$.
Among the traces used for model construction, \texttt{expert} has weighted counts of $37.58$ at annotated fault steps and $197.22$ at other steps.
These counts give smoothed relative frequencies of $0.306$ and $0.095$, yielding the term suspiciousness score $\Lambda_{\textit{Agent}}(\texttt{expert}) \approx 1.17$ (Equation~\eqref{eq:score_semantic}).
Multiplying this score by the weight $1/2$ gives a contribution of approximately $0.58$ to the step content score.

To illustrate the suspiciousness score of an Action--State pair, we use step~4.
Here, the operation name and the \textit{State} attribute for the error output form the Action--State pair $\rho = (\texttt{execute\_code},\allowbreak \texttt{error})$.
Its learned suspiciousness score is $\Lambda_I(\rho) \approx -1.05$, indicating that this pair occurs relatively more often at other steps than at annotated fault steps.
\end{runningexample}

\subsubsection{State Abstraction and Transition Estimation}
\label{subsec:dtmc_training}

\method groups steps by their \textit{Action} and \textit{State} content to compare execution order across traces, following prior work on state and transition abstraction~\cite{du2019deepstellar,song2024luna}.
It first converts each step's \textit{Action} and \textit{State} fields into a feature vector.
Using these vectors, it constructs a state mapping that assigns probabilities over abstract states to each step.
It then uses these probabilities to estimate the DTMC's initial distribution from the first step of each trace and its transition matrix from consecutive steps within each trace.

\paragraph{Step feature vectors.}
To group steps by their operations and outcomes, \method first converts their \textit{Action} and \textit{State} fields into numerical vectors.
Action features include the action identifiers defined in Section~\ref{subsec:scoring} and normalized terms from operation names and arguments.
State features contain normalized terms from entry names and values.

For each field, \method fits a separate term frequency--inverse document frequency (TF-IDF) transformation~\cite{salton1988term} using the steps from these traces.
TF-IDF discounts features that occur in many steps.
\method concatenates the two vectors and applies principal component analysis (PCA).
PCA retains the $d$ directions with the largest variance, giving each step a $d$-dimensional representation.

\paragraph{State probabilities.}
\method fits a Gaussian mixture model (GMM)~\cite{bishop2006pattern} to the reduced vectors.
Each of its $K$ components defines an abstract state $S_k$.
For a given step, the GMM computes the probability that its vector belongs to each component.
The fitted TF-IDF transformations, PCA projection, and GMM together define the state mapping $\phi$, which returns a column vector of state probabilities.
\begin{equation}
\label{eq:state_probabilities}
\mathbf{q}_t = \phi(\textit{Action}_t,\textit{State}_t).
\end{equation}
The $k$th entry of $\mathbf{q}_t$ is the probability that step $t$ belongs to state $S_k$.
Retaining the full vector preserves uncertainty in state assignment: a step can contribute to several states when estimating transitions.

\paragraph{Estimating the DTMC}
\method uses these state probability vectors to estimate the initial distribution and transition matrix.
For each state $S_k$, it multiplies the state's probability at the first step of each trace by the trace weight $w_i$ defined in Section~\ref{subsec:scoring}.
Summing these weighted probabilities across traces gives the initial count $\eta_k$.

Transition counts come from consecutive steps within each trace.
For a transition from $S_j$ to $S_k$, each consecutive pair contributes the preceding step's probability of $S_j$ multiplied by the current step's probability of $S_k$.
\method multiplies this contribution by the trace weight and sums over all consecutive pairs in these traces to obtain the transition count $A_{jk}$.

Finally, \method adds a smoothing constant $\beta$ to each count and normalizes the initial counts and each row of transition counts:
\begin{equation}
\label{eq:dtmc_parameters}
\pi_k = \frac{\eta_k+\beta}{\sum_{\ell=1}^{K}\eta_\ell+K\beta},
\qquad
T_{jk} = \frac{A_{jk}+\beta}{\sum_{\ell=1}^{K}A_{j\ell}+K\beta}.
\end{equation}
Smoothing keeps the initial and transition probabilities positive even when their counts are zero, avoiding infinite transition surprisal during attribution.

\begin{figure}[!htbp]
\centering
\includegraphics[width=\linewidth]{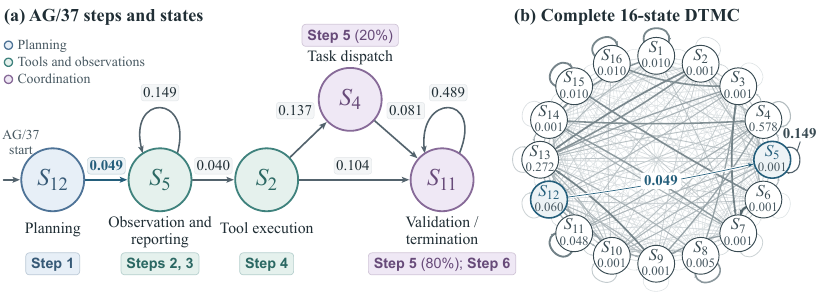}
\caption{Test trace \texttt{AG/37} and the complete 16-state DTMC.
\textbf{(a)} State numbers match those in~(b). The percentages show how likely step~5 is to belong to each indicated state under the GMM. Arrow values give one-step transition probabilities. A loop returns to the same state.
\textbf{(b)} The value below $S_k$ gives its initial probability $\pi_k$. The width of the arrow from $S_j$ to $S_k$ indicates the transition probability $T_{jk}$. Both panels highlight $S_{12}\to S_5$ ($0.049$) between steps~1 and~2.}
\Description{The left panel follows the six AG/37 steps. Both panels use the state numbers of the complete DTMC. Step 1 starts in S12. The transition to S5 at step 2 has probability 0.049. The loop at S5 for step 3 has probability 0.149. The transition to S2 at step 4 has probability 0.040. At step 5, the state probabilities are about 80 percent for S11 and 20 percent for S4. The transition probabilities from S2 to these states are 0.104 and 0.137, respectively. Step 6 is in S11. The loop at S11 has probability 0.489 and the transition from S4 to S11 has probability 0.081. The right panel shows all 16 model states and their 256 directed transitions. Each node shows its initial probability, pi sub k, which is 0.060 for S12. Arrow width indicates T sub j k, the probability of moving from state j to state k. Both panels highlight the arrow from S12 at step 1 to S5 at step 2. Its transition probability is 0.049.}
\label{fig:dtmc_construction}
\end{figure}

\begin{runningexample}
\label{ex:state-model}
Figure~\ref{fig:dtmc_construction} relates the six steps of test trace \texttt{AG/37} (Example~\ref{ex:step-representation}) to the DTMC fitted on the model construction partition of the same split (Section~\ref{subsec:rq3}).
Panel~(a) shows the states associated with these steps. The state numbers come directly from the complete DTMC in panel~(b).

\textit{Initial state.}
At step~1, \texttt{Cubing\_Expert} receives the task and plan. This step maps to the planning state, $S_{12}$.
The initial distribution $\pi$ gives the probability of starting in each model state, with $\pi_{12}\approx0.060$ for planning.

\textit{State transitions.}
At step~2, \texttt{Cubing\_Expert} proposes ``red, white''. The highlighted transition from planning ($S_{12}$) to observation and reporting ($S_5$) has probability $T_{12,5}\approx0.049$.
At step~3, \texttt{Verification\_Expert} confirms the answer. Both steps map to model state $S_5$, giving the self-loop with probability $T_{5,5}\approx0.149$.

Step~4 maps to tool execution ($S_2$). At step~5, the GMM assigns about $80\%$ probability to validation/termination ($S_{11}$) and $20\%$ to task dispatch ($S_4$).
At step~6, \texttt{Geometry\_Expert} terminates the session. This step maps to $S_{11}$.
\end{runningexample}

During failure attribution, the fitted mapping assigns state probabilities to steps in a new failure trace.
The learned DTMC then supplies the transition probabilities used to evaluate their execution order (Section~\ref{subsec:inference}).

\subsection{Failure Attribution}
\label{subsec:inference}

\begin{algorithm}[!t]
\caption{\method: Failure Attribution Phase
}
\label{alg:failure-attribution}
\small
\algrenewcommand\algorithmicrequire{\textbf{Input:}}
\algrenewcommand\algorithmicensure{\textbf{Output:}}
\begin{algorithmic}[1]
\Require Failure trace $R = (r_1, \ldots, r_n)$, its task description, and learned model $(\Lambda_c, \Lambda_I, \phi, \pi, T)$
\Ensure Predicted responsible agent $\hat{a}$ and fault step $\hat{t}$
\State $\big(\langle \textit{Agent}_t, \textit{Action}_t, \textit{State}_t \rangle\big)_{t=1}^{n} \gets \Call{ExtractTriples}{R, \text{its task description}}$\label{line:test-triples}
\For{$t = 1, \ldots, n$}\label{line:step-loop}
    \State $(\{\omega_{t,c}\}_c, I_t) \gets \Call{ExtractTerms}{\textit{Agent}_t, \textit{Action}_t, \textit{State}_t}$\label{line:test-interactions}
    \State $u_t \gets \sum_{c} \sum_{\text{distinct }v\text{ in field }c} \omega_{t,c}(v)\,\Lambda_c(v)$
    \If{$I_t$ is nonempty and every pair in $I_t$ appears in $\Lambda_I$}
        \State $u_t \gets u_t + \frac{1}{|I_t|} \sum_{\rho \in I_t} \Lambda_I(\rho)$
    \EndIf
    \State $\mathbf{q}_t \gets \phi(\textit{Action}_t, \textit{State}_t)$\label{line:step-state}
\EndFor\label{line:step-loop-end}
\State $(p_1, \ldots, p_n) \gets \softmax(u_1, \ldots, u_n)$\label{line:normalize-content}
\State $\hat{a} \gets \operatorname*{arg\,max}_{a\text{ among agents in }R} \sum_{t:\,\textit{Agent}_t=a} p_t$\label{line:select-agent} \Comment{Stage 1 (WHO); first-appearing agent breaks ties}
\For{$t = 1, \ldots, n$}\label{line:transition-loop}
    \State $b_t \gets \mathbf{q}_1^\top\pi$ \textbf{if} $t = 1$ \textbf{else} $\mathbf{q}_{t-1}^\top T \mathbf{q}_t$
    \State $h_t \gets -\log b_t$
    \State $e_t \gets p_t h_t$
\EndFor\label{line:transition-loop-end}
\State $\hat{t} \gets \operatorname*{arg\,max}_{t:\,\textit{Agent}_t=\hat{a}} e_t$\label{line:select-step} \Comment{Stage 2 (WHEN); earliest step breaks ties}
\State \Return $(\hat{a}, \hat{t})$\label{line:return-pair}
\end{algorithmic}
\end{algorithm}

Failure traces can contain errors and later responses from several agents.
To assess each agent across its steps, \method sums the normalized content scores for those steps and selects the agent with the largest total as WHO.
It then ranks the selected agent's steps for WHEN by weighting their normalized content scores with transition surprisal.
This gives greater weight to suspicious content at transitions that are less likely under the learned DTMC (Algorithm~\ref{alg:failure-attribution}).

\subsubsection{Identifying the Responsible Agent (WHO)}
\label{subsec:who}

For a new failure trace, \method uses the term scores learned in Section~\ref{subsec:scoring} to evaluate each step.
It multiplies each field term's score by its within-field weight and sums the contributions across the \textit{Agent}, \textit{Action}, and \textit{State} fields.
If the step contains Action--State interaction terms and all of them were observed during model construction, it adds their mean score.
Otherwise, the interaction contribution is zero and \method uses the field-term evidence alone.
The interaction contribution represents the full set of pairs at a step; requiring a learned score for every pair avoids using only an observed subset.
The result is the step content score $u_t$ (Algorithm~\ref{alg:failure-attribution}, lines~\ref{line:step-loop}--\ref{line:step-loop-end}).
A higher $u_t$ indicates that the step's content is more strongly associated with the annotated fault steps used for model construction.

To aggregate evidence across steps, \method normalizes the step content scores within the trace using softmax:
\begin{equation}
\label{eq:who_selection}
p_t = \frac{\exp(u_t)}{\sum_{\tau=1}^{n} \exp(u_\tau)}.
\end{equation}
The resulting normalized content scores $p_t$ are nonnegative and sum to one, representing each step's relative share of the trace's content evidence.
A larger $p_t$ gives that step more weight in attribution.
Using these scores prevents negative step content scores from canceling positive evidence during aggregation.
\method sums them over each agent's steps and selects the agent with the largest total as the responsible agent $\hat{a}$ (Algorithm~\ref{alg:failure-attribution}, lines~\ref{line:normalize-content}--\ref{line:select-agent}).
If agents tie, it selects the one that first appears in the trace.

\begin{samepage}
\begin{runningexample}
\label{ex:who}
The identification of the responsible agent (WHO) proceeds as follows:
\begin{enumerate}
\item \textit{Compute step scores.}
Across the six steps of \texttt{AG/37}, the step content scores are $(u_1, \ldots, u_6)\allowbreak \approx (-0.92,\allowbreak 4.91,\allowbreak 3.90,\allowbreak -4.60,\allowbreak 0.67,\allowbreak -0.38)$.
\item \textit{Normalize across steps.}
Applying Equation~\eqref{eq:who_selection} yields $(p_1, \ldots, p_6) \approx (0.002,\allowbreak 0.722,\allowbreak 0.262,\allowbreak <0.001,\allowbreak 0.010,\allowbreak 0.004)$, so routine intake at step~1 ($p_1 \approx 0.002$) does not offset step~2.
\item \textit{Aggregate by agent.}
Summing $p_t$ by agent gives $0.724$ for \texttt{Cubing\_Expert} (steps~1, 2), $0.272$ for \texttt{Verification\_Expert} (steps~3, 5), $0.004$ for \texttt{Geometry\_Expert} (step~6), and $<0.001$ for \texttt{Computer\_terminal} (step~4), selecting $\hat{a} = \texttt{Cubing\_Expert}$.
\end{enumerate}
\end{runningexample}
\end{samepage}

\subsubsection{Localizing the Fault Step (WHEN)}
\label{subsec:when}

The selected agent's steps are the candidate fault locations.
For every step in the full trace, \method obtains a state probability vector using the mapping learned in Section~\ref{subsec:dtmc_training}.
For each step, \method computes a \emph{transition score} $b_t$.
For $t \ge 2$, this score evaluates the transition from the preceding step to the current step using their state probabilities and the learned DTMC.
The two steps may belong to different agents.
For the first step, it instead uses the initial state distribution:
\begin{equation}
\label{eq:transition_score}
b_1 = \mathbf{q}_1^\top\pi,\qquad
b_t = \mathbf{q}_{t-1}^\top T\mathbf{q}_t\quad(t \ge 2).
\end{equation}
For $t \ge 2$, a larger $b_t$ indicates a more likely transition under the learned DTMC; for the first step, it indicates greater support from the initial state distribution.

To account for execution order, \method gives greater weight to fault-associated content when the transition from the preceding step is uncommon under the learned DTMC.
This weight, called \emph{transition surprisal} $h_t$, is the negative logarithm of $b_t$, so a smaller transition score produces a larger weight.
\method multiplies each step's normalized content score $p_t$ by $h_t$ to obtain the combined ranking score $e_t$:
\begin{equation}
\label{eq:step_selection}
h_t = -\log b_t,\qquad
e_t = p_t h_t.
\end{equation}
\method selects the candidate with the largest combined score as the fault step $\hat{t}$.
If several steps tie, it selects the earliest one.
It returns the predicted pair $(\hat{a},\hat{t})$ (Algorithm~\ref{alg:failure-attribution}, lines~\ref{line:select-step}--\ref{line:return-pair}).

\begin{samepage}
\begin{runningexample}
\label{ex:when}
The identification of the fault step (WHEN) proceeds as follows:
\begin{enumerate}
\item \textit{Evaluate transitions.}
Across the six steps of \texttt{AG/37}, Equation~\eqref{eq:transition_score} produces the transition scores $(b_1, \ldots, b_6)\allowbreak \approx (0.060,\allowbreak 0.049,\allowbreak 0.149,\allowbreak 0.040,\allowbreak 0.110,\allowbreak 0.407)$.
\item \textit{Compute surprisal.}
The corresponding transition surprisals are $(h_1, \ldots, h_6)\allowbreak \approx (2.82,\allowbreak 3.01,\allowbreak 1.90,\allowbreak 3.22,\allowbreak 2.20,\allowbreak 0.90)$.
\item \textit{Combine the scores.}
The combined ranking scores are $(e_1, \ldots, e_6)\allowbreak \approx (0.006,\allowbreak 2.170,\allowbreak 0.498,\allowbreak <0.001,\allowbreak 0.023,\allowbreak 0.003)$.
\item \textit{Select the fault step.}
Among \texttt{Cubing\_Expert}'s steps, $e_2 \approx 2.170$ exceeds $e_1 \approx 0.006$, so \method returns $(\hat{a}, \hat{t}) = (\texttt{Cubing\_Expert}, 2) = (a^\ast, t^\ast)$.
\end{enumerate}
\end{runningexample}
\end{samepage}

\section{Experimental Evaluation}
\label{sec:experiment}

We evaluated \method through the following four research questions (RQs):
\begin{compactitem}
    \item \textbf{RQ1 (Attribution accuracy):} \rqone
    \item \textbf{RQ2 (Hyperparameter analysis):} \rqtwo
    \item \textbf{RQ3 (State analysis):} \rqthree
    \item \textbf{RQ4 (LLM usage):} \rqfour
\end{compactitem}

Failure attribution requires identifying both the responsible agent and the fault step to direct debugging to a specific action.
RQ1 assesses whether \method improves accuracy at these two levels compared with existing methods.
The execution model depends on how step representations are mapped to abstract states.
RQ2 examines how the state count $K$ and PCA dimension $d$ affect WHO and WHEN accuracy and the learned transition structure, providing evidence for configuring this abstraction.
Attribution accuracy alone does not reveal which execution behaviors the learned states represent.
RQ3 examines these behaviors and their transitions in benchmark traces to connect the abstract model with concrete agent activities.
Finally, \method uses an LLM to extract step representations and performs subsequent analysis without further LLM queries.
RQ4 examines whether this design reduces the API calls and token consumption required for failure attribution.

\subsection{Experimental Setup}
\label{subsec:experimental_setup}

\subsubsection{Dataset}
We evaluated all methods on the \whowhen benchmark~\cite{zhang2025agent}, which contains 184 failure traces with 4,092 execution steps in total.
Each trace contains an execution log with human annotations of the responsible agent $a^\ast$ and the fault step $t^\ast$ defined in Section~\ref{subsec:task}.
The benchmark consists of two subsets:
\begin{itemize}
    \item \textbf{Algorithm-Generated (AG):} 126 traces (1,614 steps, averaging 12.8 steps per trace) from multi-agent systems generated by agent-creation algorithms for web and assistant tasks.
    \item \textbf{Hand-Crafted (HC):} 58 traces (2,478 steps, averaging 42.7 steps per trace) from manually designed multi-agent systems.
    Compared with AG traces, HC traces feature longer execution sequences (42.7 \vs 12.8 steps) and higher communication frequencies among agents.
\end{itemize}

\subsubsection{Baseline Techniques}
We compared \method with three baseline methods:
\begin{itemize}
    \item \textbf{Causal and Dependency Analysis (\chief and \falat):}
    \chief~\cite{wang2026flat} constructs a causal graph over subtasks, agents, and steps, and checks intermediate outputs backward against the ground-truth task answer to isolate faults.
    Following its original design, \chief takes the ground-truth answer of each task as an input.
    \falat~\cite{rafi2026falat} extracts data and control dependencies between steps and prompts an LLM to evaluate counterfactual outcomes, testing whether modifying a candidate step would prevent task failure.

    \item \textbf{Spectrum-Based Fault Localization (\famas):}
    \famas~\cite{ge2025introducing} adapts Spectrum-Based Fault Localization (SBFL)~\cite{jones2005empirical,abreu2007accuracy} to multi-agent systems.
    By re-executing tasks, \famas collects execution traces from passing and failing runs, extracts \triple triples, and ranks them by association with failures using the Kulczynski2 formula~\cite{naish2011model}.
\end{itemize}

\subsubsection{Evaluation Protocol}
\label{subsec:evaluation_protocol}
We grouped \whowhen traces by the identifier of the question given to the agents (\texttt{question\_ID}).
If traces with different question IDs had identical sequences of speakers and messages, we merged their groups.
For example, the Algorithm-Generated trace \texttt{AG/105} and the Hand-Crafted trace \texttt{HC/52} share a question ID and form a two-trace group.
When both traces are used for model construction, each receives weight $1/2$ under the weighting rule in Section~\ref{subsec:scoring}.

We used 20 task-grouped splits, each with separate partitions for model construction and testing. In each split, we assigned approximately 80\% of the \whowhen question IDs to model construction and 20\% to testing.
If a task group spanned both partitions, we excluded its traces from the model construction partition and retained its test traces.
Using the remaining traces in the model construction partition, \method constructed the model described in Section~\ref{subsec:model_construction} by computing term suspiciousness scores ($\Lambda_c, \Lambda_I$), fitting the PCA projection and GMM state abstraction, and estimating the DTMC parameters ($\pi, T$).
The \triple triples were extracted once per trace and reused across splits to avoid redundant LLM calls.
We evaluated \method, \chief, \falat, and \famas on the same test traces in each split.
For every method, we reported the mean accuracy across these test partitions for the overall benchmark and for the AG and HC subsets.

\subsubsection{Evaluation Metrics}
\label{subsec:evaluation_metrics}
We evaluated attribution accuracy, abstract transition structure, and LLM resource consumption using the following metrics:
\begin{itemize}
    \item \textbf{WHO Accuracy (Responsible Agent Identification):} The percentage of traces in a test partition whose predicted responsible agent matches the ground-truth annotation:
    \[
    \text{WHO accuracy} = \frac{\text{number of test traces with }\hat{a} = a^\ast}{\text{total number of test traces}} \times 100\%.
    \]
    \item \textbf{WHEN Accuracy (Fault Step Localization):} The percentage of traces in a test partition whose predicted fault step exactly matches the annotated fault step:
    \[
    \text{WHEN accuracy} = \frac{\text{number of test traces with }\hat{t} = t^\ast}{\text{total number of test traces}} \times 100\%.
    \]
    \item \textbf{WHEN Accuracy with Tolerance:} The percentage of traces in a test partition whose predicted fault step is within $k$ steps of the annotated fault step:
    \[
    \text{WHEN accuracy}(k) = \frac{\text{number of test traces with }|\hat{t} - t^\ast| \le k}{\text{total number of test traces}} \times 100\%.
    \]
    Setting $k = 0$ gives exact WHEN accuracy.
    Following prior multi-agent attribution studies~\cite{zhang2025agent,zhu2026stepfinder}, we also reported accuracy with tolerances from one to five steps.
    \item \textbf{Number of Distinct State Transitions:}
    This metric is the number of distinct directed state transitions observed during model construction~\cite{du2019deepstellar}.
    It shows how many different ways agent activities follow one another under the chosen state abstraction.
    The count helps compare the transition structures produced by different state abstractions on the same traces.
    \[
    \begin{aligned}
    &\text{Number of distinct state transitions}\\
    &\quad = \left|\left\{(S_j,S_k)\mid S_j\rightarrow S_k\text{ is observed during model construction}\right\}\right|.
    \end{aligned}
    \]
    \item \textbf{Distinct Transition Coverage (DTCov):} DTCov measures the percentage of distinct state transitions observed during model construction in each split that also occur in its test traces~\cite{du2019deepstellar}.
    Such a transition is covered if it occurs at least once in the test traces.
    \[
    \mathrm{DTCov} = \frac{\text{number of these transitions exercised by test traces}}
    {\text{number of distinct transitions observed during model construction}} \times 100\%.
    \]
    \item \textbf{API Calls:} The total number of LLM API requests made during failure attribution across the benchmark traces for each method and LLM backbone, including failed requests and reruns.
    \item \textbf{Total Tokens:} The sum of input and output tokens recorded for these requests, including usage from failed requests and reruns.
\end{itemize}

\subsubsection{Implementation Details}
\label{subsec:implementation}
For term normalization, \method applied suffix stripping, which removes common word endings (\eg, converting \texttt{reported} to \texttt{report}).
For state abstraction, each feature received a prefix: a label placed before its text to indicate whether it is an action identifier, an action term, or a state term.
This kept action identifiers and action terms with the same text as separate features.
In the TF-IDF input for state abstraction, we retained each feature once per field and omitted single-digit terms.
For content scoring, we retained single-digit terms from the \textit{Action} and \textit{State} fields (Section~\ref{subsec:scoring}).
By default, \method retained $d = 32$ principal components from the concatenated TF-IDF vectors and fitted a GMM with $K = 16$ states using diagonal covariance matrices and 10 random restarts.
For the transition count and DTCov, we assigned each step to the state with the highest GMM probability (Section~\ref{subsec:dtmc_training}).
Section~\ref{subsec:rq2} evaluates the impact of varying $K$ and $d$.

We used smoothing constants of $0.075$ for field terms, $0.4$ for Action--State interaction terms, and $\beta = 0.1$ for DTMC counts (Sections~\ref{subsec:scoring} and~\ref{subsec:dtmc_training}).
A term absent from the vocabulary built for a field during model construction receives that field's default score.
This score is computed by applying the field's smoothing rule with zero counts for the term in both the \textit{fault} and \textit{other} classes.

We evaluated all methods across three LLM backbones: DeepSeek-V4-Flash (default), GPT-4o-mini, and Qwen3.6-35B-A3B.
All three backbones were queried via APIs in non-thinking mode.

\subsection{RQ1: Attribution Accuracy}
\label{subsec:rq1}

An error introduced by one agent can propagate through subsequent interactions, making its source difficult to identify.
RQ1 evaluates how accurately \method identifies the responsible agent and fault step compared with existing attribution methods.

\paragraph{General patterns across benchmarks and targets.}
Table~\ref{tab:attribution_accuracy} reports failure attribution accuracy averaged over the 20 task-grouped test partitions for each LLM backbone on the \whowhen benchmark.

\begin{table}[t]
\caption{Mean attribution accuracy (\%) on \whowhen across three LLM backbones. 
}
\label{tab:attribution_accuracy}
\centering
\small
\setlength{\tabcolsep}{4pt}
\renewcommand{\arraystretch}{1.0}
\begin{tabularx}{\linewidth}{ll*{6}{>{\raggedleft\arraybackslash}X}}
\toprule
\multirow{2}{*}{\textbf{Backbone}} & \multirow{2}{*}{\textbf{Method}} & \multicolumn{2}{c}{\textbf{Algorithm-Generated}} & \multicolumn{2}{c}{\textbf{Hand-Crafted}} & \multicolumn{2}{c}{\textbf{Overall}} \\
\cmidrule(lr){3-4}\cmidrule(lr){5-6}\cmidrule(l){7-8}
& & WHO $\uparrow$ & WHEN $\uparrow$ & WHO $\uparrow$ & WHEN $\uparrow$ & WHO $\uparrow$ & WHEN $\uparrow$ \\
\midrule
& \chief & \underline{58.33} & 33.33 & 54.55 & \underline{18.18} & \underline{57.14} & 28.57 \\
& \falat & 46.15 & \underline{38.46} & 50.00 & 8.33 & 47.37 & \underline{28.95} \\
& \famas & 40.86 & 23.41 & \textbf{63.50} & 10.46 & 48.43 & 19.06 \\
\rowcolor{lightgray}
\cellcolor{white}\multirow{-4}{*}{\textit{\shortstack[l]{DeepSeek-\\V4-Flash}}} & \textbf{\method} & \textbf{72.05} & \textbf{45.67} & \underline{60.88} & \textbf{21.15} & \textbf{68.37} & \textbf{37.77} \\
\midrule
& \chief & \underline{52.00} & \textbf{24.00} & 50.00 & 8.33 & \underline{51.35} & \underline{18.92} \\
& \falat & 41.67 & 16.67 & 36.36 & \textbf{18.18} & 40.00 & 17.14 \\
& \famas & 36.45 & 20.20 & \textbf{57.49} & 8.01 & 43.39 & 16.01 \\
\rowcolor{lightgray}
\cellcolor{white}\multirow{-4}{*}{\textit{\shortstack[l]{GPT-4o-\\mini}}} & \textbf{\method} & \textbf{52.33} & \underline{22.88} & \underline{55.82} & \underline{13.89} & \textbf{53.48} & \textbf{20.02} \\
\midrule
& \chief & \underline{54.17} & \underline{29.17} & 42.86 & \underline{14.29} & \underline{50.00} & \underline{23.68} \\
& \falat & 50.00 & \underline{29.17} & \underline{50.00} & \underline{14.29} & \underline{50.00} & \underline{23.68} \\
& \famas & 46.60 & 9.71 & 44.83 & 3.45 & 45.96 & 7.45 \\
\rowcolor{lightgray}
\cellcolor{white}\multirow{-4}{*}{\textit{\shortstack[l]{Qwen3.6-\\35B-A3B}}} & \textbf{\method} & \textbf{56.79} & \textbf{30.39} & \textbf{56.72} & \textbf{19.58} & \textbf{56.79} & \textbf{27.02} \\
\bottomrule
\end{tabularx}
\par\smallskip
\begin{minipage}{\linewidth}
\footnotesize\raggedright
\textit{Notes.} WHO and WHEN denote agent- and step-level accuracy, respectively; higher is better. \textbf{Bold} and \underline{underline} indicate the best and second-best results within each backbone and column; tied values receive the same marking. All entries report mean accuracies across the same 20 task-grouped test partitions.
\end{minipage}
\end{table}

The experimental results revealed two patterns across attribution targets and benchmark subsets:
\begin{compactitem}
    \item \textbf{WHO accuracy exceeded WHEN accuracy across all configurations.}
    Across all evaluated techniques and backbones, identifying the responsible agent (WHO) achieved higher accuracy than localizing the fault step (WHEN).
    Agent identification selects among 2--5 candidate agents per trace, whereas fault localization searches an execution horizon averaging 12.8 steps in AG and 42.7 steps in HC.
    In addition, subsequent steps frequently log runtime exceptions or tool errors that mask the initial fault origin.

    \item \textbf{Fault localization was more challenging on Hand-Crafted traces.}
    For \method, WHEN accuracy was lower on HC traces than on AG traces across all backbones (e.g., 21.15\% \vs 45.67\% under DeepSeek-V4-Flash).
    HC traces are more than three times longer than AG traces and feature dense multi-turn dialogues, which allow incorrect claims and intermediate results to propagate across intermediate interactions before causing task failure.
\end{compactitem}

\paragraph{Comparison across attribution paradigms.}
As shown in Table~\ref{tab:attribution_accuracy}, \method achieved the highest overall accuracy across both attribution targets under the default DeepSeek-V4-Flash backbone.
Specifically, \method achieved 68.37\% WHO and 37.77\% WHEN, outperforming the causal baseline \chief by 11.23 and 9.20 percentage points, the counterfactual baseline \falat by 21.00 and 8.82 percentage points, and the spectrum-based baseline \famas by 19.94 and 18.71 percentage points.
This advantage persisted across alternative backbones: \method achieved the top overall WHO accuracy under GPT-4o-mini (53.48\%) and Qwen3.6-35B-A3B (56.79\%), as well as the top overall WHEN accuracy (20.02\% and 27.02\%, respectively).

These performance differences reflect the underlying diagnostic mechanisms.
First, causal and dependency baselines rely on reference answers or LLM queries during failure attribution.
In our evaluated configuration, \chief requires the ground-truth task answer to perform backward verification along its causal graph.
\falat constructs inter-step dependency graphs and relies on repeated LLM queries to simulate counterfactual execution.
\method uses an LLM to extract step triples and requires no ground-truth task answers.
After extraction, it localizes faults by combining term suspiciousness with DTMC transition surprisal over abstract states, without further LLM queries.
Second, \famas collects pass/fail spectra over unordered \triple triples across 20 task replays per case.
Because it ignores temporal transition order and depends on re-execution spectra, \famas achieved lower WHEN accuracy (19.06\%, 16.01\%, and 7.45\% across backbones).
\method instead models directed state transitions via a DTMC on single execution traces, capturing the temporal dynamics of execution without requiring task re-execution.

We also observed specific conditions where baseline assumptions provided localized advantages.
Under GPT-4o-mini, \chief attained a higher AG WHEN accuracy (24.00\% \vs 22.88\% for \method), and \falat attained a higher HC WHEN accuracy (18.18\% \vs 13.89\%).
These gains reflect \chief's access to ground-truth reference answers and \falat's multi-turn counterfactual prompting, which we analyze further in Section~\ref{subsec:rq4}.
On HC traces, \famas achieved higher WHO accuracy under DeepSeek-V4-Flash and GPT-4o-mini (63.50\% and 57.49\%) by aggregating spectra across repeated task replays, though its step localization accuracy (WHEN) remained below 11\%.

\begin{figure}[!t]
\centering
\includegraphics[width=\linewidth,trim=0 6pt 0 3pt,clip]{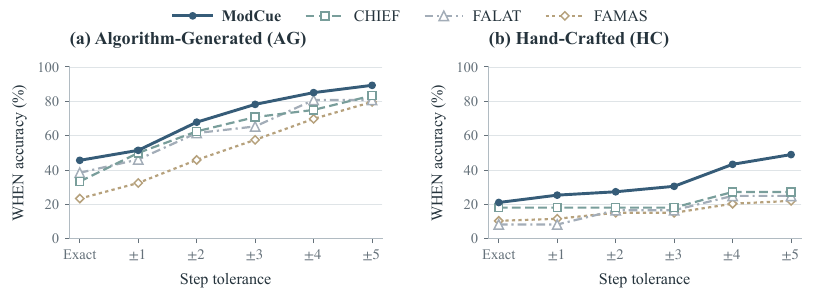}
\caption{Mean WHEN accuracy across 20 task-grouped test partitions on (a) Algorithm-Generated and (b) Hand-Crafted traces using DeepSeek-V4-Flash. The horizontal axis gives the step tolerance, and the vertical axis gives WHEN accuracy (\%). Exact uses $k=0$; $\pm k$ accepts predictions within $k$ steps of the annotated fault step. Colors, line styles, and markers distinguish the four methods.}
\label{fig:step_tolerance}
\Description{Two line plots compare fault-step localization accuracy as the allowed step tolerance increases on the AG and HC subsets. Separate curves show the four attribution methods.}
\end{figure}

\paragraph{Fault step localization under tolerance windows.}
Figure~\ref{fig:step_tolerance} reports mean WHEN accuracy across step tolerances from exact matching ($k=0$) to a five-step window ($k=5$) under DeepSeek-V4-Flash.

Expanding the evaluation window from exact match ($k=0$) to a two-step tolerance ($k=2$) increased \method's WHEN accuracy from 45.67\% to 67.87\% on AG traces.
At $k=5$, \method reached 89.31\% on AG, outperforming \chief (83.33\%), \falat (80.77\%), and \famas (79.66\%).
On HC traces, \method's accuracy increased from 21.15\% at $k=0$ to 49.02\% at $k=5$, compared with 27.27\% for \chief, 25.00\% for \falat, and 22.10\% for \famas.
A tolerance of $k=5$ allows a prediction to differ from the annotated fault step by up to five steps in either direction.
Inspecting this window around the predicted step covers at most 11 steps, over 74\% fewer than the mean HC trace length of 42.7 steps.

\begin{findingbox}[unbreakable]
\textbf{Answer to RQ1.}
\method outperformed causal, counterfactual, and spectrum-based baselines in overall attribution accuracy across all three LLM backbones, achieving 68.37\% WHO and 37.77\% WHEN under DeepSeek-V4-Flash.
\method requires no ground-truth task answers and makes no further LLM queries after triple extraction.
Under a five-step tolerance window ($k=5$), \method bounded 89.31\% of AG faults and 49.02\% of HC faults, substantially reducing the search space for debugging.
\end{findingbox}
\FloatBarrier

\subsection{RQ2: Hyperparameter Analysis}
\label{subsec:rq2}

The state count $K$ and PCA dimension $d$ influence how execution steps are grouped into abstract states and which transitions the DTMC learns.
RQ2 examines how these choices affect WHO and WHEN accuracy, as well as the number of distinct state transitions and Distinct Transition Coverage (DTCov). These metrics describe how many distinct transition types are observed during model construction and what fraction of them are exercised by test traces.

\begin{figure}[!t]
\centering
\includegraphics[width=\linewidth]{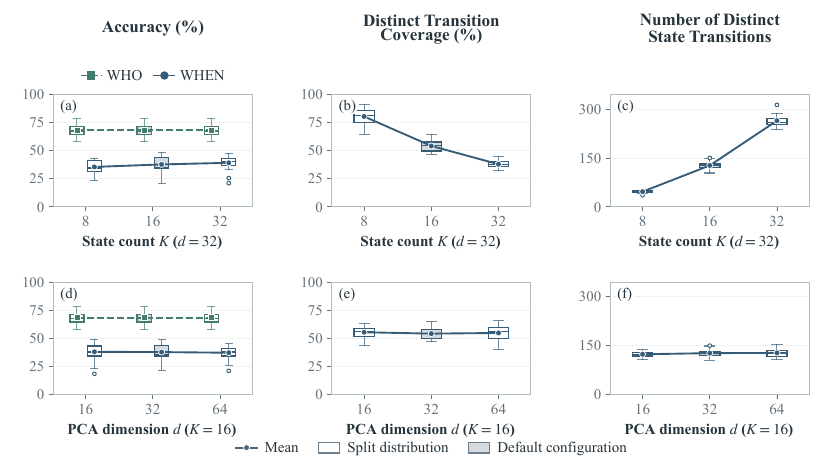}
\caption{WHO and WHEN accuracy (a, d), Distinct Transition Coverage (DTCov; b, e), and the number of distinct state transitions observed during model construction (c, f) on \whowhen. The top row varies $K$ ($d=32$); the bottom row varies $d$ ($K=16$). Lines connect means; green squares denote WHO and blue circles denote WHEN. Boxes show medians and interquartile ranges over 20 task-grouped splits; whiskers reach the most extreme observations within 1.5 interquartile ranges of the box. Open circles mark outliers; gray boxes mark the default ($K=16, d=32$).
}
\label{fig:abstraction_size}
\Description{Six panels of boxplots summarize WHO and WHEN accuracy, Distinct Transition Coverage (DTCov), and the number of distinct state transitions as K or d varies. WHO accuracy is unchanged across configurations within each split. Increasing K raises mean WHEN accuracy and the number of distinct state transitions while reducing DTCov; changing d produces smaller changes.}
\end{figure}

\paragraph{Experimental design.}
We conducted this analysis on \whowhen using the default DeepSeek-V4-Flash backbone.
We varied the state count $K \in \{8, 16, 32\}$ at fixed PCA dimension $d = 32$, and varied $d \in \{16, 32, 64\}$ at fixed $K = 16$.
All configurations were evaluated on the same 20 task-grouped splits.
Figure~\ref{fig:abstraction_size} reports these four metrics (Section~\ref{subsec:evaluation_metrics}).

\paragraph{Results and analysis.}
WHO accuracy was unchanged within each split and averaged $68.37\%$ over the 20 splits (Figure~\ref{fig:abstraction_size}(a) and~(d)).
WHO uses only normalized content scores, which do not depend on $K$ or $d$.
These parameters affect the state abstraction and transition surprisal used for WHEN (Section~\ref{subsec:inference}).
\begin{itemize}
    \item \textbf{Impact of state count ($K$):}
    Figure~\ref{fig:abstraction_size}(a--c) shows that increasing $K$ from 8 to 32 raised mean WHEN accuracy from $35.55\%$ to $39.22\%$.
    Over the same range, the mean number of distinct state transitions increased from $46.65$ to $264.50$, while mean DTCov decreased from $80.40\%$ to $37.95\%$.
    The default $K = 16$ yielded $37.77\%$ WHEN accuracy with $54.20\%$ DTCov.
    Increasing $K$ gives the GMM more components with which to separate action--outcome patterns, allowing a finer state abstraction.
    The larger set of observed transition types is consistent with this increase in granularity, while the lower DTCov shows that the same test traces revisited a smaller proportion of those types.
    WHEN combines content evidence with transition surprisal, whereas DTCov measures the fraction of transition types observed during model construction that reappear in the test traces.
    The higher WHEN accuracy despite lower DTCov shows why coverage alone is insufficient for selecting the state count for fault localization.

    \item \textbf{Impact of PCA dimension ($d$):}
    Varying $d$ changed mean WHEN accuracy by at most $0.84$ percentage points (Figure~\ref{fig:abstraction_size}(d--f)).
    Mean DTCov ranged from $54.20\%$ to $55.43\%$, and the mean number of distinct state transitions ranged from $123.65$ to $127.85$.
    At fixed $K$, increasing $d$ preserves more directions of variation in the step features while keeping the number of abstract states unchanged.
    The small changes in transition count and coverage show that the larger feature space has little effect on these two summaries of the state model.
    These results favor a compact feature representation, because retaining additional directions of variance did not improve mean WHEN accuracy within the evaluated range.
\end{itemize}

\FloatBarrier
\begin{findingbox}[unbreakable]
\textbf{Answer to RQ2.}
WHO accuracy remained unchanged across the evaluated configurations.
Increasing $K$ raised mean WHEN accuracy and the number of distinct state transitions, while reducing the fraction of those transitions exercised by test traces (DTCov).
The configuration with the highest DTCov did not yield the highest WHEN accuracy.
Increasing $d$ produced similar values for both transition metrics without improving mean WHEN accuracy over the tested range.
\end{findingbox}

\subsection{RQ3: State Analysis}
\label{subsec:rq3}

The learned model represents an execution as transitions between abstract states.
To understand what this representation captures, RQ3 examines the agent activities grouped within each state across tasks and follows the state transitions along a real failure trace.

\begin{figure}[t]
\centering
\includegraphics[width=\linewidth]{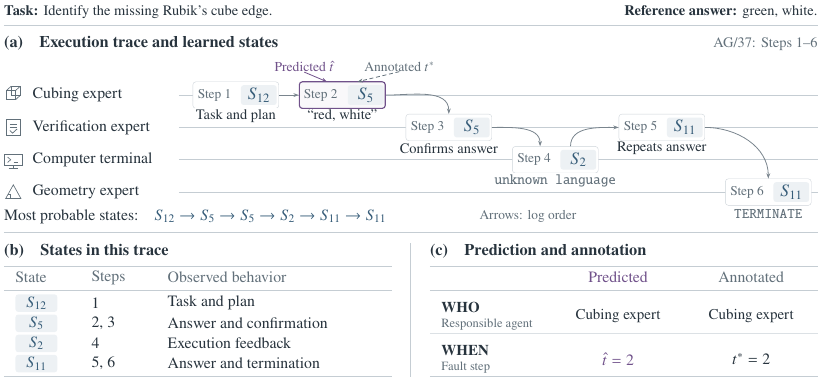}
\caption{Learned states and failure attribution for test trace \texttt{AG/37} (Example~\ref{ex:ag37}). (a) All six steps across four agent lanes. Arrows between steps follow log order, and state labels show the most probable GMM assignments. The solid purple pointer marks the predicted fault step $\hat{t}$ and the dashed gray pointer marks the annotated fault step $t^\ast$. (b) Trace-specific behaviors associated with each state. (c) \method and the annotators both identify \texttt{Cubing\_Expert} at step 2 ($\hat{t} = t^\ast = 2$).}
\label{fig:rq3_ag37}
\Description{A six-step trace crosses four agent lanes and visits four abstract states. The predicted and annotated fault markers coincide at step 2, where Cubing expert answers red, white instead of the reference green, white.}
\end{figure}

\paragraph{Evaluation design.}
We analyzed the learned states and their transitions at two granularities:
(1) across the traces used for model construction and testing, examining the operational roles and task-group distributions of the $16$ states (Table~\ref{tab:state_contents}); and
(2) on test trace \texttt{AG/37} (Example~\ref{ex:ag37}), examining the state sequence alongside agent interactions and the predicted fault step (Figure~\ref{fig:rq3_ag37}).
We used the default configuration ($K = 16, d = 32$) with triples extracted by DeepSeek-V4-Flash and analyzed one task-grouped split in which \texttt{AG/37} belonged to the test partition.

\paragraph{Results and analysis.}

\textit{(1) State interpretation and cross-task distribution.}
Table~\ref{tab:state_contents} summarizes the 16 learned abstract states.
The semantic categories summarize the prevalent behaviors of the steps assigned to each state.
The states captured three primary categories of multi-agent activities: tool execution and observation ($S_2, S_5, S_7$), task planning and code generation ($S_{12}, S_{13}$), and collaborative coordination ($S_3, S_4, S_6, S_9, S_{10}, S_{11}, S_{14}$).
Common agent activities recurred across diverse workflows: task dispatch ($S_4$), code generation ($S_{13}$), and tool execution ($S_2$) each appeared in over 80 task groups used for model construction and at least 20 test task groups.
In contrast, $S_1$, $S_8$, $S_{15}$, and $S_{16}$ each appeared in only one task group used for model construction and corresponded to task-specific operations.

\begin{table}[!htbp]
\caption{Behavioral interpretation and task-group distribution of abstract states ($K=16, d=32$).}
\label{tab:state_contents}
\centering
\small
\setlength{\tabcolsep}{4pt}
\renewcommand{\arraystretch}{1.12}
\begin{tabularx}{\linewidth}{@{}cll>{\raggedright\arraybackslash}Xrr@{}}
\toprule
\multirow{2}{*}{\textbf{State}} & \multirow{2}{*}{\textbf{Primary Agent}} & \multirow{2}{*}{\textbf{Frequent Action}} & \multirow{2}{*}{\textbf{Semantic Category}} & \multicolumn{2}{c}{\textbf{Task Groups}} \\
\cmidrule(l){5-6}
& & & & \shortstack[r]{\textbf{Model}\\\textbf{construction}} & \textbf{Test} \\
\midrule
$S_1$ & Orchestrator & \texttt{update\_ledger} & Ledger schema initialization & 1 & 0 \\
$S_2$ & Computer\_terminal & \texttt{execute\_code} & Tool execution and environment feedback & 86 & 24 \\
$S_3$ & Orchestrator & \texttt{report\_next\_speaker} & Turn coordination (speaker announcement) & 16 & 5 \\
$S_4$ & Orchestrator & \texttt{request} & Task dispatch and instruction & 89 & 22 \\
$S_5$ & FileSurfer & \texttt{report} & Observation and reporting & 60 & 17 \\
$S_6$ & Orchestrator & \texttt{select\_next\_speaker} & Dynamic agent selection & 15 & 4 \\
$S_7$ & WebSurfer & \texttt{click} & Browser navigation and interaction & 38 & 12 \\
$S_8$ & Orchestrator & \texttt{report\_ledger} & Domain-specific ledger reporting & 1 & 0 \\
$S_9$ & Orchestrator & \texttt{report\_ledger} & Structured progress synchronization & 18 & 4 \\
$S_{10}$ & Orchestrator & \texttt{report} & Inter-agent status reporting & 46 & 15 \\
$S_{11}$ & Verification\_Expert & \texttt{report} & Solution validation and termination check & 74 & 18 \\
$S_{12}$ & Orchestrator & \texttt{propose\_plan} & Goal decomposition and planning & 50 & 17 \\
$S_{13}$ & Orchestrator & \texttt{propose\_code} & Code synthesis and modification proposal & 88 & 20 \\
$S_{14}$ & Orchestrator & \texttt{update\_ledger} & Dynamic plan updating and status tracking & 24 & 10 \\
$S_{15}$ & Orchestrator & \texttt{update\_ledger} & Specialized ledger instruction & 1 & 0 \\
$S_{16}$ & Orchestrator & \texttt{report\_ledger} & Forum search ledger update & 1 & 0 \\
\bottomrule
\end{tabularx}
\par\smallskip
\begin{minipage}{\linewidth}
\footnotesize\raggedright
\textit{Notes.} Each step is assigned to its most probable GMM state for this summary. Primary Agent denotes the most frequent agent role among the steps used for model construction that are assigned to the state. Frequent Action denotes the most frequent operation in the extracted Action fields. Task Groups report the number of distinct \whowhen task groups containing at least one step assigned to the state in the corresponding partition.
\end{minipage}
\end{table}

The coordinator message \texttt{"Next speaker WebSurfer"} appeared in 385 steps across 40 task groups used for model construction.
These steps were assigned to four states ($S_3, S_6, S_{10}, S_{14}$) and had different extracted action identifiers.
Examples include \texttt{report\_next\_speaker} in $S_3$, \texttt{select\_next\_speaker} in $S_6$, \texttt{report} in $S_{10}$, and \texttt{update\_ledger} in $S_{14}$.
These identifiers contribute to the step vectors used for state abstraction (Section~\ref{subsec:dtmc_training}).

\textit{(2) Trace-level inspection.}
Figure~\ref{fig:rq3_ag37} shows the six steps of test trace \texttt{AG/37} (Example~\ref{ex:ag37}) in four agent lanes.
It labels each step with its most probable state from Example~\ref{ex:state-model} and marks the predicted and annotated fault steps.
Examples~\ref{ex:who} and~\ref{ex:when} give the corresponding WHO and WHEN calculations.

In the 16-state model, planning ($S_{12}$) was the most probable state at step~1.
The answer at step~2 and its confirmation by another agent at step~3 both had $S_5$ as their most probable state (panels~(a)--(b)).
These steps instantiate the observation and reporting category summarized in Table~\ref{tab:state_contents}.
The transition from planning to reporting at steps~1--2 had probability $T_{12,5}\approx 0.049$, and the reporting self-transition at steps~2--3 had probability $T_{5,5}\approx 0.149$.
The most probable state changed to $S_2$ when the terminal reported an execution error at step~4.

At step~5, \texttt{Verification\_Expert} reformatted and repeated the answer.
The GMM assigned about $80\%$ probability to validation/termination ($S_{11}$) and $20\%$ to task dispatch ($S_4$).
Panel~(a) therefore labels step~5 as $S_{11}$, while both probabilities contributed to the transition scores for steps~5 and~6 (Equation~\eqref{eq:transition_score}).

\begin{findingbox}[unbreakable]
\textbf{Answer to RQ3.}
The learned states grouped steps by their extracted actions and recorded outcomes, covering tool calls, planning, and coordination.
Coordination states recurred across workflows, while some abstract states contained task-specific ledger operations.
On the test trace in Example~\ref{ex:ag37}, \method identified the annotated responsible agent and fault step.
\end{findingbox}

\subsection{RQ4: LLM Usage}
\label{subsec:rq4}

Repeated LLM queries and task re-execution can require processing the same task or trace multiple times.
RQ4 compares API calls and token consumption to assess the LLM usage of \method, which extracts step representations once per trace and performs subsequent analysis without further LLM queries.

\begin{figure}[t]
\centering
\includegraphics[width=\linewidth]{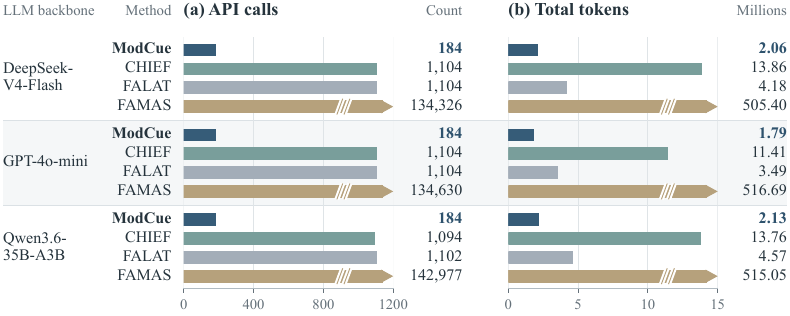}
\caption{LLM usage across three backbones. Horizontal bars show (a) API calls and (b) total tokens in millions; method names identify each row within a backbone group, and colors distinguish methods. Double slashes and arrowheads mark bars that exceed the displayed axis range; labels report the full values. All values are measured totals, including failed requests and reruns.}
\label{fig:rq4_usage}
\Description{Horizontal bar plots compare measured API calls and token consumption for four methods across three backbones. Method names identify each row. \method has the lowest values in each group; \famas bars extend beyond the displayed range, with labels reporting the full totals.}
\end{figure}

\paragraph{Experimental design.}
We measured API calls and total token consumption across the 184 \whowhen failure traces for \method, \chief, \falat, and \famas under each of the three LLM backbones, as shown in Figure~\ref{fig:rq4_usage}.
\method reused the extracted \triple triples across evaluation splits, with state abstraction, DTMC parameter estimation, and fault localization implemented through matrix operations.

\paragraph{Results and analysis.}
Across all three backbones, \method used fewer LLM API calls and tokens than the compared baselines.

\textit{(1) Comparison with prompting-based baselines (\chief and \falat).}
For each LLM backbone, \method required exactly one API call per trace, totaling 184 calls across the benchmark.
In contrast, \chief and \falat used approximately six API calls per trace, with measured totals of 1,094--1,104 and 1,102--1,104 calls per backbone, respectively, including failed requests and reruns.
Because these multi-turn queries repeatedly feed expanding execution histories into the prompt context, their token consumption escalates rapidly.
With DeepSeek-V4-Flash, \method used 2.06 million tokens, achieving an 85.2\% reduction compared with \chief (13.86 million tokens) and a 50.8\% reduction compared with \falat (4.18 million tokens).
Consistent savings held across the other backbones: \method reduced token usage by 84.3\% and 84.5\% relative to \chief on GPT-4o-mini and Qwen3.6-35B-A3B, and by 48.8\% and 53.2\% relative to \falat.

\textit{(2) Comparison with spectrum-based baseline (\famas).}
While prompting methods incur high context overhead during multi-turn queries, spectrum-based fault localization requires repeated task re-execution.
To collect pass/fail spectra, \famas required 20 replays per task, incurring over 134,000 requests and exceeding 500 million tokens on every backbone: 505.40 million tokens on DeepSeek-V4-Flash, 516.69 million on GPT-4o-mini, and 515.05 million on Qwen3.6-35B-A3B.
In contrast, \method performed post-hoc log analysis without replays, requiring only 184 API calls and approximately 2 million tokens per backbone (2.06, 1.79, and 2.13 million tokens, respectively).
Consequently, \famas used over 700 times as many API calls and approximately 241--289 times as many tokens as \method while delivering lower attribution accuracy (Table~\ref{tab:attribution_accuracy}).

\begin{findingbox}
\textbf{Answer to RQ4.}
\method requires exactly one LLM call per trace, performing all subsequent fault localization via matrix operations.
Across three backbones, it reduced token consumption by 84.3\%--85.2\% compared with \chief and by 48.8\%--53.2\% compared with \falat.
Compared with \famas, \method eliminated task re-execution.
\famas used 241--289 times as many tokens as \method.
\end{findingbox}

\section{Threats to Validity}
\label{sec:threats}

\paragraph{Internal Validity.}
Threats to internal validity concern confounding factors that could influence attribution accuracy.
One threat stems from stochastic decoding in LLM backbones during triple extraction.
To mitigate this threat, we queried all backbones with a decoding temperature of zero to ensure deterministic outputs.
For \method, we extracted \triple triples once per trace and reused them across evaluation splits.
Another threat concerns the implementation correctness of baseline comparisons.
To mitigate this threat, we used official open-source implementations for \chief and \famas.
For \falat, which lacks public source code, we faithfully re-implemented its algorithm and prompt templates by strictly following its paper specifications, evaluating all methods on identical trace inputs to eliminate implementation bias.

\paragraph{External Validity.}
Threats to external validity concern the generalizability of our findings.
To mitigate this threat, we evaluated \method across three LLM backbones spanning distinct architectures (DeepSeek-V4-Flash, GPT-4o-mini, and Qwen3.6-35B-A3B) and two structurally different trace subsets from \whowhen (automated Algorithm-Generated topologies and conversational Hand-Crafted dialogues).
While these traces cover diverse web, coding, and reasoning tasks, multi-agent systems in continuous physical environments remain future work.

\paragraph{Construct Validity.}
Threats to construct validity concern whether our evaluation metrics accurately reflect fault localization utility and resource overhead.
First, attribution accuracy depends on the fidelity of ground-truth labels.
To mitigate annotation bias, we adopted the curated \whowhen benchmark, whose responsible agents and fault steps were cross-verified by human domain experts.
Second, evaluating step localization solely via exact matching ($\hat{t} = t^\ast$) may underestimate practical debugging utility, as faults can propagate across adjacent steps before triggering task failures.
To mitigate this concern, we evaluated WHEN accuracy across tolerance windows up to five steps, measuring how effectively the technique bounds the inspection region for human developers.
Finally, execution latency on cloud APIs is confounded by fluctuating network conditions and server load.
We therefore operationalized resource overhead using deterministic, platform-independent metrics: API request counts and total token consumption.

\section{Related Work}
\label{sec:related_work}

We review research on failure attribution in multi-agent systems, model-based analysis of stateful deep learning systems, and fault localization in traditional software.

\subsection{Failure Analysis and Attribution in LLM-Based Multi-Agent Systems}
\label{subsec:rw_attribution}

Prior studies have characterized agentic failures and attribution benchmarks~\cite{cemri2026multi,deshpande2025trail,zhang2025agent,ma2025diagnosing,chen2026seeing}, or diagnosed and repaired harness flaws~\cite{chen2026harness}.
Below we review LLM-guided and learning-based attribution; Section~\ref{subsec:rw_fl} covers spectrum-based work.

\textit{LLM-guided approaches.}
These approaches use language models to judge or score candidate faults from execution traces.
Their designs differ in how they select diagnostic evidence and evaluate candidate steps.
Direct prompting examines logs through all-at-once analysis, step-by-step inspection, or binary search~\cite{zhang2025agent}.
To focus the inspection, scope delineation first identifies a candidate region and then localizes the fault within it~\cite{sun2026scope}.
Consensus voting and iterative judging assess candidate diagnoses through multiple evaluations~\cite{banerjee2025did,zhu2026raffles,XIE2026112763,raj2026root}.
Evidence collection can also involve searching trace segments with tools, retaining information across diagnostic rounds, or retrieving records of previous errors~\cite{zhu2026safari,yu2025correct,li2026towards}.
To account for relationships between execution steps, \chief~\cite{wang2026flat}, DCFA~\cite{wang2026dcfa}, and Adaptive Influence Graphs~\cite{bakish2026adaptive} construct graphs that guide the search for the source of an error.
Candidate faults can then be assessed through execution constraints or counterfactual reasoning.
AgentRx~\cite{barke2602agentrx} supplies constraint violations as evidence to an LLM judge, while \falat~\cite{rafi2026falat} and A2P~\cite{west2025abduct} assess whether correcting a candidate action would prevent the failure.
Language-model scores provide another form of attribution evidence: MASPrism~\cite{liu2026masprism} uses token probabilities and attention weights obtained while processing the log to rank candidates without generating a diagnostic response.

\textit{Learning-based approaches.}
These approaches learn attribution models or execution representations from data.
One route adapts language models for diagnosis.
AgenTracer~\cite{zhang2026agentracer} constructs annotated trajectories through counterfactual replay and fault injection, then trains a failure tracer through reinforcement learning.
VerifyMAS~\cite{qiao2026verifymas} constructs training examples from failure hypotheses and fine-tunes a verifier to assess those hypotheses and identify responsible agents.
Another route learns relationships between steps and agents from trace representations.
StepFinder~\cite{zhu2026stepfinder} encodes logs as sequences of step representations and learns temporal dependencies and interactions between steps.
ASCon~\cite{jiang2026ascon} learns agent and step representations by passing information between them, supporting predictions of faulty agents, faulty steps, and failure types.
ProMAS~\cite{zhao2026promas} learns representations of changes in LLM hidden states and combines Markov transitions with an error-forecasting component to anticipate errors during execution.
\method analyzes completed failure traces.
It learns term suspiciousness scores, a state abstraction, and a DTMC from annotated execution logs.
\method sums normalized content scores over each agent's steps to identify the responsible agent.
It then ranks that agent's steps by combining their normalized content scores with transition surprisal.
The LLM extracts step triples; subsequent attribution uses the learned scores and execution model.

\subsection{Model-Based Analysis of Stateful Deep Learning Systems}
\label{subsec:rw_stateful}

Execution logs support software anomaly detection~\cite{xu2009detecting}.
Fu \etal~\cite{fu2009execution} infer finite-state workflows from log event types, while Synoptic~\cite{beschastnikh2011leveraging} infers models constrained by mined temporal invariants.
DeepLog learns log sequences with a long short-term memory network to detect anomalies~\cite{du2017deeplog}.
Automata-extraction methods approximate recurrent neural network (RNN) behavior with finite-state models~\cite{weiss2018practical,giles1992learning,11570074,weiss2018extracting,dong2020towards}.
DeepStellar~\cite{du2019deepstellar} abstracts RNN hidden states into a DTMC for trace-similarity and coverage analysis, while DeepCruiser~\cite{du2018deepcruiser} uses state transitions to guide RNN testing.
Related applications include robustness analysis in Marble~\cite{du2020marble}, memorization analysis in DeepMemory~\cite{zhu2021deepmemory}, and identifying training examples for repair in RNNRepair~\cite{xie2021rnnrepair}.
PAFL~\cite{ishimoto2023pafl} constructs probabilistic finite automata and uses n-gram suspiciousness to localize faulty RNN transition sequences.
LUNA~\cite{song2024luna} abstracts Transformer representations into DTMCs and hidden Markov models for out-of-distribution detection, robustness analysis, and hallucination detection.
Whereas DeepStellar and LUNA abstract internal neural representations, \method abstracts external agent interaction logs and uses their state transitions as evidence for fault-step localization.

\subsection{Fault Localization in Traditional Software}
\label{subsec:rw_fl}

Software fault localization identifies source-code entities responsible for failures~\cite{wong2016survey}.
SBFL relates execution profiles to pass/fail outcomes~\cite{jones2005empirical,abreu2007accuracy}, while statistical debugging ranks runtime predicates by their association with failures~\cite{liblit2005scalable} or distributional differences between passing and failing runs~\cite{liu2006statistical}.
Smytzek \etal~\cite{smytzek2026execution} train decision trees on execution features, including variable values, branch conditions, and definition--use pairs, to diagnose failures; learning-to-rank methods combine features to rank suspicious locations~\cite{b2016learning,li2019deepfl}.
Mutation-based methods compare test behavior of modified programs~\cite{papadakis2015metallaxis,moon2014ask}.
Program slicing follows statement dependencies~\cite{weiser1984program,agrawal1995fault}, whereas delta debugging isolates failure-inducing state differences~\cite{zeller2002isolating}.
\famas applies spectrum-based suspiciousness to \triple representations extracted from multi-agent logs~\cite{ge2025introducing}.
\method learns term suspiciousness by comparing annotated fault steps with other steps.
For fault-step localization, it combines this content evidence with DTMC transition surprisal to account for the order of steps.

\section{Conclusion}
\label{sec:conclusion}

In this work, we proposed \method, a model-based failure attribution method for LLM-based multi-agent systems.
Different from approaches requiring repeated LLM queries, ground-truth task answers, task re-execution, or LLM fine-tuning, \method leverages one LLM call per trace to extract \triple triples and performs attribution without further LLM queries.
From annotated failure traces, it learns term suspiciousness scores for field terms and Action--State interaction terms alongside a discrete-time Markov chain (DTMC) over abstract states, then identifies WHO by summing normalized content scores by agent and locates WHEN by weighting that agent's scores with DTMC transition surprisal.

Our evaluation across three LLM backbones showed that \method outperformed causal (\chief), counterfactual (\falat), and spectrum-based (\famas) baselines in overall WHO and exact WHEN accuracy, reaching 68.37\% WHO and 37.77\% exact WHEN accuracy with DeepSeek-V4-Flash and maintaining its lead within a five-step tolerance window.
Across all three backbones, \method also reduced token consumption by 84.3\%--85.2\% over \chief and 48.8\%--53.2\% over \falat, whereas \famas required 241--289 times as many tokens and over 700 times as many API calls due to task re-execution.
State and hyperparameter analyses further showed that the learned abstract states capture recurring planning, tool-execution, and coordination behaviors across tasks, and that Distinct Transition Coverage (DTCov) alone is insufficient for selecting the state count.
In summary, combining step-content evidence with a DTMC over abstract states achieves higher overall attribution accuracy with fewer API calls and lower token consumption while narrowing the search space for debugging.

\bibliographystyle{ACM-Reference-Format} \bibliography{sample-base}
\end{document}